\documentclass[twocolumn]{bytedance_seed}

\usepackage{adjustbox}
\usepackage{needspace}
\usepackage{algorithm}
\usepackage{algorithmic}

\theoremstyle{plain}

\theoremstyle{definition}

\theoremstyle{remark}

\title{LORE: Learning to Omit Redundant Experts}

\author[1,2,*]{Haoyue~Tan}
\author[2,\dagger]{Shengnan~Wang}
\author[1,\dagger]{Youhui~Bai}
\author[2,1]{Ping~Gong}
\author[2]{Xiaoyang~Li}
\author[1]{Zewen~Jin}
\author[2]{Zhengyin~Du}
\author[1]{Cheng~Li}

\affiliation[1]{University of Science and Technology of China}
\affiliation[2]{ByteDance Seed}

\contribution[*]{Work done during an internship at ByteDance Seed}
\contribution[\dagger]{Corresponding authors}

\abstract{Expert pruning reduces the memory footprint of Mixture-of-Experts (MoE) models, but directly removing experts can degrade performance when the remaining experts are unprepared to take over. Rather than merely identifying dispensable experts, we aim to make experts dispensable through adaptation before pruning. To this end, we introduce LORE (Learning to Omit Redundant Experts), a framework that trains the model to rely on fewer experts by accounting for both expert \emph{irreplaceability} and \emph{popularity}, two key factors governing expert retention. Specifically, during supervised fine-tuning, LORE assigns differentiated routing costs across experts and adaptively updates them from observed activation frequencies, giving lower costs to more popular experts, while introducing the expected routing cost as an auxiliary training loss. Joint optimization with the task loss drives replaceable experts to transfer their tokens to popular peers that adapt to take over, while preserving irreplaceable functionality, allowing low-usage experts to be pruned afterward. We evaluate LORE on OLMoE-7B and Qwen3-30B across seven benchmarks spanning four domains, with separate fine-tuning for each domain. LORE achieves the highest average benchmark score among the compared methods at both 25\% and 50\% expert pruning ratios. Notably, at 50\% pruning, LORE outperforms the strongest competing baseline in average score by 3.7 percentage points on OLMoE-7B and 1.4 percentage points on Qwen3-30B, while retaining over 96\% of the unpruned baseline's average performance on Qwen3-30B. These results support adaptation before pruning as an effective approach to MoE compression.
}

\date{December 11, 2026}
\correspondence{Shengnan Wang at \email{shengnanwang@bytedance.com}, Youhui Bai at \email{youhuibai@ustc.edu.cn}}

\begin{document}

\maketitle

\section{Introduction}
\label{sec:introduction}
Large language models (LLMs), such as the GPT~\citep{openai2026gpt55}, Qwen~\citep{qwen2026qwen35}, and Llama~\citep{meta2025llama4} series, along with their multimodal extensions, have demonstrated impressive performance across natural language processing, computer vision, speech processing, and other related applications. Recently, Mixture-of-Experts (MoE) has become a widely adopted architecture for advanced LLMs. By activating only a small subset of experts for each input token, MoE can significantly improve model capacity without a proportional increase in computation~\citep{shazeer2017moe}.

\begin{figure}[t]
    \centering
    \includegraphics[trim=0 6 0 2,clip,width=0.9\linewidth]{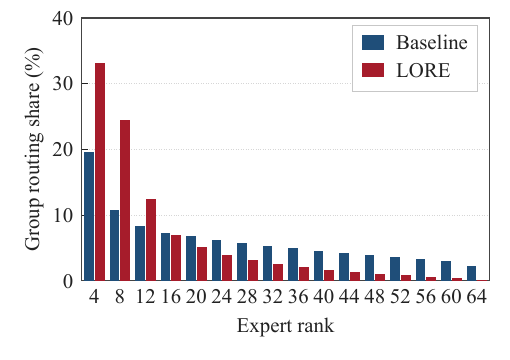}
    \caption{Expert routing distributions of the pretrained OLMoE baseline and the model adapted with our method, LORE, before pruning. On identical calibration inputs, experts are ranked by activation frequency within each layer and grouped in fours, with routing shares averaged across layers. LORE concentrates routing on fewer experts.}
    \label{fig:expert-routing-distribution}
\end{figure}

However, as modern MoE models scale to hundreds of experts per layer, sparse activation does not alleviate the storage burden of expert parameters. For example, the GLM-5.3~\citep{glm5team2026glm5,zai2026glm53} model has 256 routed experts per MoE layer, and storing these experts requires about 1.45\,TB in BF16, more than 95\% of total model storage. This storage burden is even greater for larger models such as DeepSeek-V4-Pro~\citep{deepseek2026deepseekv4}. Such massive memory requirements render MoE deployment challenging on GPUs with limited memory (e.g., 48\,GB on A40 and 80\,GB on H100 SXM)~\citep{chen2025hcsmoe,lasby2026reap,nvidia_a40,nvidia_hopper}, making model compression a critical issue.

 \begin{figure}[t]
    \centering
    \includegraphics[trim=14 10 4 10,clip,width=0.92\linewidth]{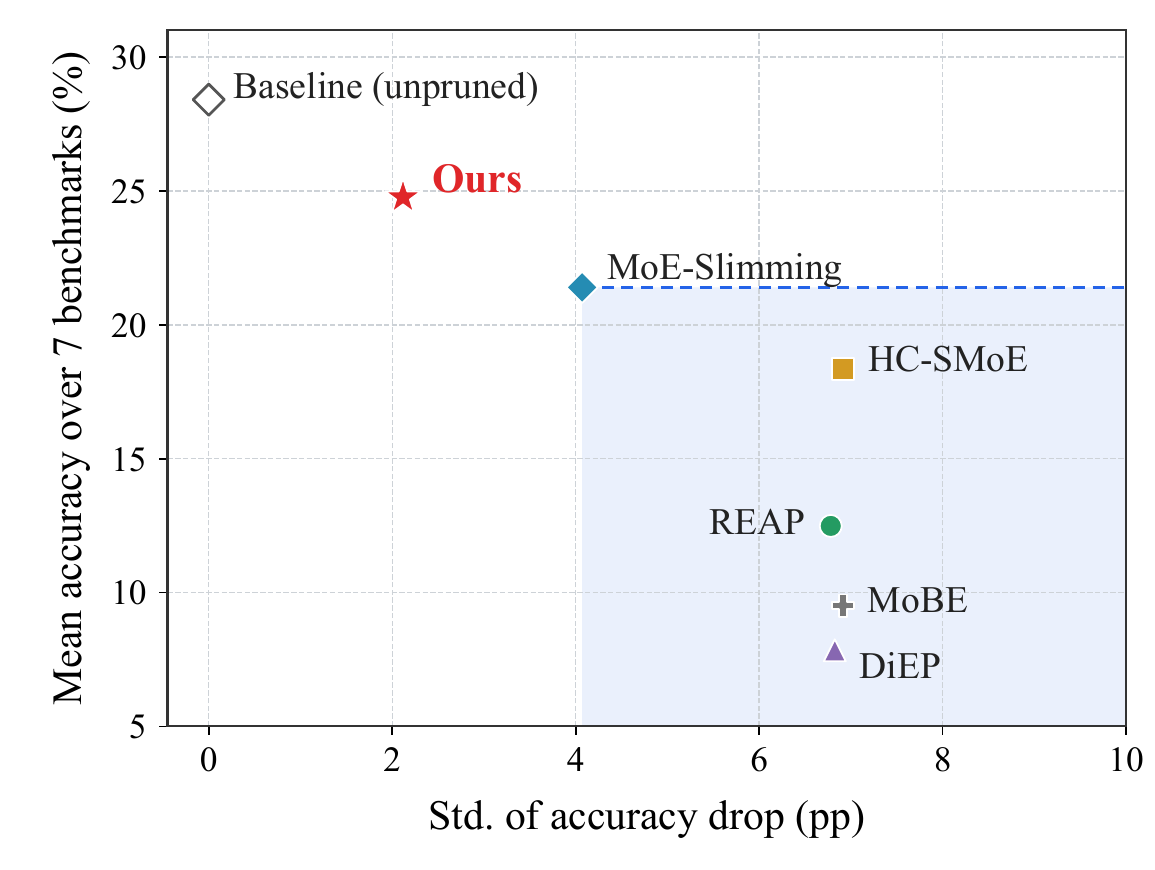}
    \caption{OLMoE-7B at 50\% compression: average score across seven
    benchmarks versus the standard deviation of accuracy drops from the
    unpruned model. Top-left is better. The blue region is dominated by
    MoE-Slimming~\citep{ding2026moeslimming}, the strongest compared compression baseline on both metrics.}
    \label{fig:comparision}
\end{figure}

Expert pruning offers a direct way to reduce the storage requirements of MoE models by removing less important experts.
Existing approaches typically assess expert importance via routing-based metrics, such as activation frequencies or gate scores, and prune experts with relatively low metric values~\citep{koishekenov2023memory,he2024efficientmoe}.
However, low metric values do not imply that an expert can be removed without disrupting the model: as shown in Figure~\ref{fig:expert-routing-distribution}, the least active half of the experts in the pretrained model still account for 30.01\% of all expert activations.
Directly eliminating these experts forces their tokens onto unprepared remaining experts, creating a mismatch between token assignments and expert capabilities that degrades performance.

This observation motivates a shift from merely identifying dispensable experts to making experts dispensable through adaptation. Rather than abruptly removing experts that the model still relies on, we encourage the model to learn to rely on fewer experts while all experts remain available. By jointly adapting the router and expert parameters, the model can gradually redistribute tokens and learn to process them under the changing routing pattern, so that experts whose usage becomes sufficiently low can then be pruned with less disruption.

To implement this idea, we introduce LORE (Learning to Omit Redundant Experts), which augments supervised fine-tuning with an auxiliary routing-cost regularizer. Specifically, LORE assigns differentiated routing costs across experts and adaptively updates them from observed activation frequencies, giving lower costs to more frequently activated experts.  Minimizing the expected routing cost alongside the task loss concentrates traffic onto fewer experts while jointly adapting the router and expert parameters to the redistributed tokens, after which low-usage experts are pruned. As shown in Figure~\ref{fig:expert-routing-distribution}, LORE substantially concentrates routing compared with the pretrained baseline, reducing the token reassignment incurred upon pruning; correspondingly, Figure~\ref{fig:comparision} shows that LORE achieves the highest average score on OLMoE-7B~\citep{muennighoff2025olmoe} at 50\% compression, with Section~\ref{sec:experiments} confirming this advantage across both models at 25\% and 50\% compression.

Our main contributions are as follows:
\begin{itemize}
    \item We propose LORE, a framework that prepares MoE models for expert pruning by learning to rely on fewer experts during supervised fine-tuning. Its central idea is to make experts dispensable through adaptation, rather than merely identify dispensable experts. Pruning decisions are made after fine-tuning according to the resulting expert usage.

    \item  We instantiate LORE via a routing-cost regularization mechanism that assigns differentiated routing costs across experts and adaptively adjusts them based on observed activation frequencies, favoring more frequently activated experts with lower costs. Jointly minimizing the expected routing cost and the task loss encourages concentrated expert usage while allowing the router and experts to adapt to redistributed tokens before pruning.

    \item We evaluate LORE on OLMoE-7B and Qwen3-30B across seven benchmarks spanning four domains, with domain-specific fine-tuning. LORE achieves the highest average benchmark score among the compared compression methods on both models at 25\% and 50\% compression. Component ablations further support the role of routing-cost regularization in improving tolerance to expert pruning.
\end{itemize}

\section{Background and Related Work}
\label{sec:preliminaries}
\subsection{Mixture-of-Experts}

\label{moe}
Mixture-of-Experts (MoE) expands model capacity through conditional computation, activating only a small subset of experts for each token.
This decouples total parameter count from per-token
computation, allowing model capacity to grow without a
proportional increase in computational cost.

For notation, consider a model with $L$ sparse MoE layers.
Layer $l$ contains $E_l$ experts
$\{F_{l,i}\}_{i=1}^{E_l}$ and activates $k_l$ experts per token.
Given a token representation $\mathbf{x}_{l,t}$, the router
produces logits $\mathbf{z}_{l,t}\in\mathbb{R}^{E_l}$,
which define the routing probabilities and selected experts:
\begin{equation}
    p_{l,t,i}
    = \operatorname{softmax}(\mathbf{z}_{l,t})_i,
    \qquad
    \mathcal{K}_{l,t}
    = \operatorname{TopK}(\mathbf{p}_{l,t}, k_l).
    \label{eq:background-routing}
\end{equation}
The MoE output is a weighted combination of the selected
expert outputs:
\begin{equation}
    \begin{aligned}
        \mathbf{y}_{l,t}
        &= \sum_{i\in\mathcal{K}_{l,t}}
        \tilde{p}_{l,t,i}F_{l,i}(\mathbf{x}_{l,t}),\\
        \tilde{p}_{l,t,i}
        &= \frac{p_{l,t,i}}
        {\sum_{j\in\mathcal{K}_{l,t}}p_{l,t,j}},
        \qquad i\in\mathcal{K}_{l,t}.
    \end{aligned}
    \label{eq:background-output}
\end{equation}
Here, $p_{l,t,i}$ denotes the pre-selection probability of routing token $t$ to expert $i$ in layer $l$, and $\tilde{p}_{l,t,i}$ denotes the renormalized gating weight over the selected experts in the sparse forward pass.

Although computational cost is greatly reduced through sparse activation, storage pressure remains unrelieved, since experts that are inactive for the current token may still be activated by other tokens and hence cannot be easily eliminated. To address this storage issue, existing MoE compression methods primarily explore expert pruning and expert sharing, which we review next.

\subsection{Expert Pruning}
\label{sec:expert-pruning}
Expert pruning reduces the memory requirements of MoE models by removing less important experts. Existing methods typically use routing statistics or expert outputs to guide pruning. Early approaches select experts based on activation frequencies and gate scores~\citep{koishekenov2023memory,lu2024notallexpertsar}, while \citet{lasby2026reap} estimate expert importance by averaging the product of the routing weight and expert output $\ell_2$ norm over tokens assigned to each expert.

Directly pruning experts, however, introduces a mismatch between the router and the remaining experts that degrades model performance. To mitigate this loss, several methods have been proposed to improve pruning decisions or recover accuracy after pruning: \citet{bai2025diep} relax discrete expert selection into a continuous optimization problem, \citet{hyeon2026routercalibration} calibrate the router after pruning, and other works follow static expert or intra-expert channel pruning with post-pruning recovery training~\citep{muzio2024seermoe,ding2026moeslimming}.

However, these methods may still forcibly remove experts while the model relies on them, leaving the remaining experts unable to handle the suddenly redistributed tokens. Even if post-pruning fine-tuning is applied, performance recovery can be limited, especially when the roles of the removed experts are difficult to replace.

\subsection{Expert Sharing}
Instead of directly eliminating experts, expert sharing methods reduce model storage by sharing all or part of the weights across experts. \citet{li2024merge} and \citet{chen2025hcsmoe} group similar experts according to their routing patterns or outputs and merge their weights. Rather than merging entire experts, \citet{gu2025d2moe} represent the weights of each expert as a base shared across experts plus low-rank expert-specific residuals, while \citet{chen2025mobe} express them as weighted combinations over a common matrix bank. Post-compression fine-tuning is similarly adopted in this category to recover accuracy~\citep{li2024merge,li2026submoe}.

However, similarity in routing patterns or outputs on calibration data does not ensure functional equivalence across diverse inputs, so merging weights can blur specialized expert capabilities~\citep{lasby2026reap}. Meanwhile, methods that share partial weights constrain each expert to low-rank residuals or combinations over a common matrix bank, which limits its dedicated capacity and can incur substantial approximation errors, especially at high compression ratios~\citep{gu2025d2moe,chen2025mobe}.

\begin{figure*}[t]
    \centering
    \includegraphics[trim=0 8 28 6,clip,width=0.76\linewidth]{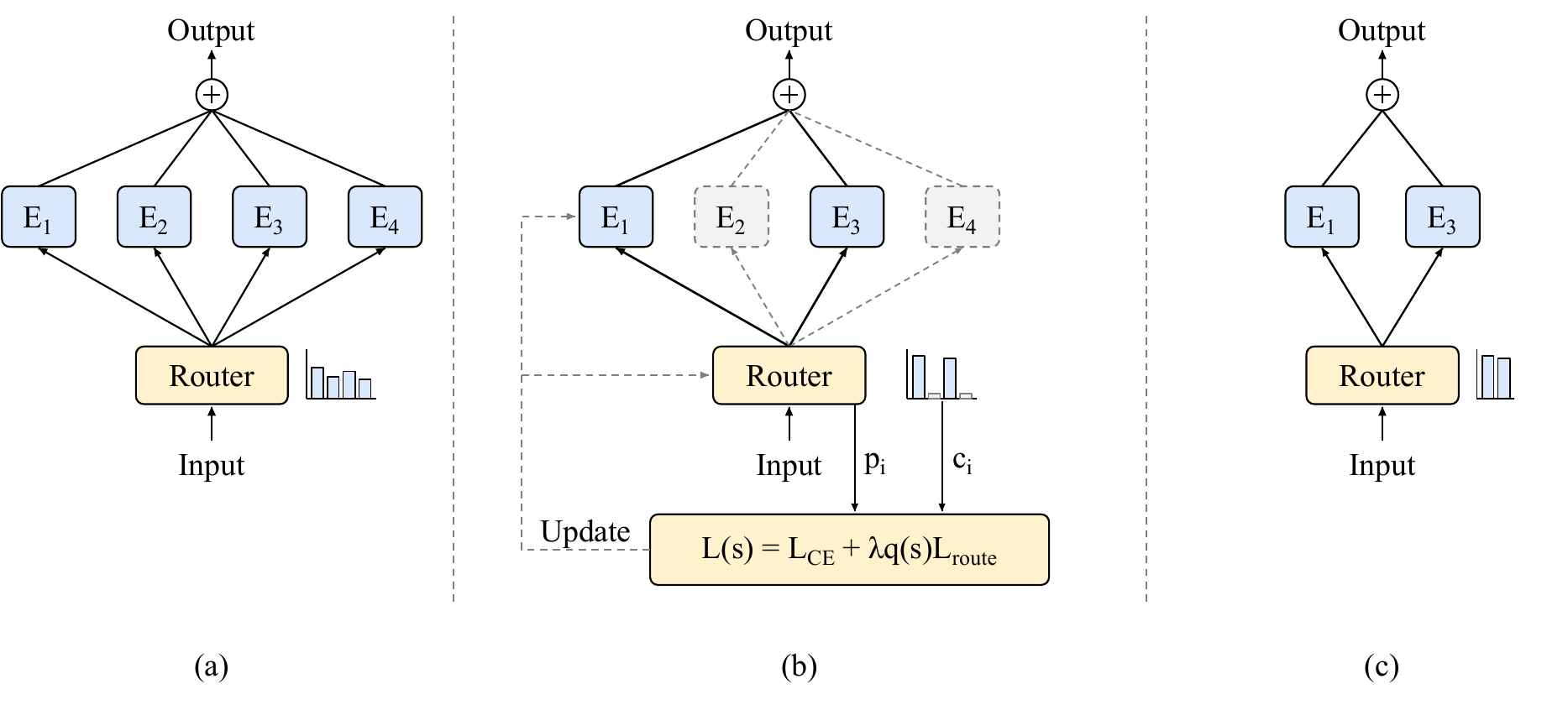}
     \caption{Overview of LORE. Starting from a pretrained MoE (a), LORE learns to omit redundant experts during fine-tuning (b) and subsequently prunes them to obtain a compact MoE (c). Here, $p_i$ and $c_i$ denote the routing probability and popularity-guided routing cost of expert $\mathrm{E}_i$, and $L(s) = L_{\mathrm{CE}} + \lambda q(s) L_{\mathrm{route}}$ combines the task loss $L_{\mathrm{CE}}$ with the routing-cost loss $L_{\mathrm{route}}$ under coefficient $\lambda$ and warmup schedule $q(s)$ at step $s$.}
     \label{fig:LORE}
\end{figure*}

\Needspace{6\baselineskip}
\section{Methodology}
\label{sec:method}

\subsection{Motivation}
\label{sec:motivation}
Between the two compression paradigms reviewed above, expert sharing is more intrusive to the model, as it either modifies expert structures via decomposition or fuses weights across experts, whereas expert pruning cleanly preserves the standard MoE architecture and inference pipeline. Focusing on expert pruning, however, raises a fundamental question: what makes an expert worth retaining? We argue that retention hinges on two complementary factors: \emph{popularity} and \emph{irreplaceability}. Existing usage-based pruning emphasizes the former, while similarity-based sharing gauges the latter indirectly through static metrics.

These two aspects do not always agree, because popularity reflects how frequently the model currently \emph{uses} an expert, whereas irreplaceability reflects how much the model truly \emph{needs} it, i.e., whether other experts can take over its role without substantially hurting task performance. Several popular experts may share overlapping functions that could be consolidated onto one or a few representatives, while a less-used expert may provide specialized capabilities that are hard to substitute. More importantly, replaceability itself can be reshaped through training: experts that initially handle different inputs can learn to absorb one another's workloads as the router and expert parameters jointly adapt. Rather than relying on static snapshots or reacting only after removal, we therefore reconcile popularity and irreplaceability via adaptation \emph{before} pruning.

Following this principle, we propose LORE, as illustrated in Figure~\ref{fig:LORE}. With all experts remaining available during fine-tuning, LORE assigns popularity-guided differentiated routing costs across experts and introduces a corresponding auxiliary loss alongside the task objective, effectively rehearsing token redistribution ahead of actual pruning. Through training, gradients of this joint objective stimulate a more concentrated token distribution among functionally overlapping experts, adapt the model to the shifting token assignments, and oppose routing changes that would harm irreplaceable functionality. In the following, we first present differentiated routing regularization and joint adaptation in Section~\ref{sec:routing-regularization}, then detail how expert popularity guides cost assignment and dynamic updates in Section~\ref{sec:routing-cost}, and finally describe usage-based expert pruning in Section~\ref{sec:lore-pruning}.

\begin{algorithm}[t]
\caption{LORE: Adaptation and Usage-Based Expert Pruning}
\label{alg:LORE}
\small
\renewcommand{\algorithmicrequire}{\textbf{Input:}}
\renewcommand{\algorithmicensure}{\textbf{Output:}}
\begin{algorithmic}[1]
\REQUIRE Model $\theta_0$; training data $\mathcal{D}$; total steps $S$, task-only steps $1 \le s_0 < S$, warmup steps $T_{\mathrm{w}} \ge 1$; refresh interval $R \ge 1$; regularization weight $\lambda>0$; pruning ratio $\gamma$
\ENSURE Pruned model $\theta$ and pruned expert index set $\mathcal{P}$
\STATE $\theta \leftarrow \theta_0;\; H_{l,i} \leftarrow 0,\;\forall l, i$
\FOR{$s = 1, \ldots, S$}
    \STATE Forward pass on batch $\mathcal{B}_s \sim \mathcal{D}$ to obtain $\mathcal{L}_{\mathrm{CE}}, \{p_{l,t,i}\}, \{\mathcal{K}_{l,t}\}$
    \STATE Accumulate non-padding Top-$k_l$ assignment counts $H_{l,i}$
    \IF{$s \le s_0$}
        \STATE Update $\theta$ using $\nabla_\theta \mathcal{L}_{\mathrm{CE}}$
    \ELSE
        \STATE $q(s) \leftarrow \frac{1}{2}\bigl[1 - \cos\bigl(\pi \min\{1, (s - s_0)/T_{\mathrm{w}}\}\bigr)\bigr]$
        \STATE Compute $\mathcal{L}_{\mathrm{route}}$ via Eqs.~\eqref{eq:lore-token-loss}--\eqref{eq:lore-routing-loss}
        \STATE Update $\theta$ using $\nabla_\theta\bigl(\mathcal{L}_{\mathrm{CE}} + \lambda q(s)\mathcal{L}_{\mathrm{route}}\bigr)$
    \ENDIF
    \IF{$s \ge s_0$ \textbf{and} $(s - s_0) \bmod R = 0$}
        \STATE Rank $\{H_{l,i}\}_{i=1}^{E_l}$ descending to obtain $r_{l,i}$ for each layer $l$
        \STATE Set routing costs $c_{l,i}$ via Eq.~\eqref{eq:lore-cost} and reset $H_{l,i} \leftarrow 0,\;\forall l, i$
    \ENDIF
\ENDFOR
\STATE $H_{l,i} \leftarrow 0,\;\forall l, i$;\; accumulate non-padding Top-$k_l$ counts $H_{l,i}$ over training samples from $\mathcal{D}$
\STATE Compute normalized shares $f_{l,i}$ via Eq.~\eqref{eq:lore-pruning-share}
\STATE Select index set $\mathcal{P}=\{(l,i)\}$ of the $B=\lfloor \gamma\sum_{l=1}^L E_l\rfloor$ experts with smallest $f_{l,i}$ across layers (retaining at least $k_l$ per layer)
\STATE Remove $\{F_{l,i}\}_{(l,i) \in \mathcal{P}}$ and their corresponding router rows from $\theta$
\STATE \textbf{return} $\theta, \mathcal{P}$
\end{algorithmic}
\end{algorithm}

\subsection{Differentiated Routing Regularization and Joint Adaptation}
\label{sec:routing-regularization}

We begin with \emph{irreplaceability}. Directly measuring whether an expert can be replaced is difficult, as it depends not only on current expert capabilities, but also on how the router and other experts adapt once workloads shift. We therefore account for irreplaceability implicitly by encouraging workload transfer during fine-tuning and using task feedback to guide this process.

\paragraph{Differentiated routing costs.}
Task training alone does not promote the consolidation of overlapping expert functions. To provide such an impetus without predetermining which experts will be removed, we assign differentiated, token-independent routing costs $\{c_{l,i}\}_{i=1}^{E_l}\subset[0,1]$ within each layer $l$ (constructed and updated in Section~\ref{sec:routing-cost}). Using the pre-selection router probabilities $p_{l,t,i}$ in Eq.~\eqref{eq:background-routing}, we define the expected routing cost for token $t$ in layer $l$ as
\begin{equation}
\ell_{\mathrm{route}}^{(l,t)} = \sum_{i=1}^{E_l} p_{l,t,i}\,c_{l,i},
\label{eq:lore-token-loss}
\end{equation}
which exposes all $E_l$ experts to the cost signal while leaving the sparse Top-$k_l$ forward pass unchanged. Averaging Eq.~\eqref{eq:lore-token-loss} across all $L$ layers and non-padding token positions $\mathcal{T}$ yields the routing-cost loss:
\begin{equation}
\mathcal{L}_{\mathrm{route}} = \frac{1}{L}\sum_{l=1}^{L}\frac{1}{|\mathcal{T}|}\sum_{t\in\mathcal{T}}\ell_{\mathrm{route}}^{(l,t)}.
\label{eq:lore-routing-loss}
\end{equation}
Note that if all experts shared the same routing cost, $\ell_{\mathrm{route}}^{(l,t)}$ would be constant and yield zero gradient, whereas with differentiated costs, it follows that
\begin{equation}
\frac{\partial \ell_{\mathrm{route}}^{(l,t)}}{\partial z_{l,t,i}}
    = p_{l,t,i}\bigl(c_{l,i}-\bar{c}_{l,t}\bigr),\qquad
\bar{c}_{l,t} = \sum_{j=1}^{E_l}p_{l,t,j}\,c_{l,j}.
\label{eq:lore-gradient}
\end{equation}
Minimizing $\mathcal{L}_{\mathrm{route}}$ thus favors experts with below-average cost ($c_{l,i}<\bar{c}_{l,t}$) and suppresses those above it. Because $c_{l,i}$ is shared across tokens within layer $l$, this objective creates a layer-wide pressure toward a common pool of lower-cost experts, rather than merely sharpening each token's routing distribution independently.

\paragraph{Task-guided workload transfer.}
Optimizing $\mathcal{L}_{\mathrm{route}}$ alone, however, would indiscriminately push tokens toward cheaper experts regardless of prediction quality. We therefore optimize  the model by combining $\mathcal{L}_{\mathrm{route}}$ with the task cross-entropy loss $\mathcal{L}_{\mathrm{CE}}$:
\begin{equation}
\mathcal{L}(s) = \mathcal{L}_{\mathrm{CE}} + \lambda q(s)\mathcal{L}_{\mathrm{route}},
\label{eq:lore-objective}
\end{equation}
where $\mathcal{L}_{\mathrm{CE}}$ is evaluated on supervised target tokens, and $\lambda>0$ balances routing regularization against task learning. Following regularization warmup~\citep{zhao2024gradient}, $q(s)\in[0,1]$ stays at $0$ during an initial $s_0$-step task-only phase so that the pretrained model can first adapt to the target task distribution, and then smoothly ramps up to $1$ over $T_{\mathrm{w}}$ steps for a stable transition to joint optimization.

Under this joint objective, when a higher-cost expert's functionality can be well learned by lower-cost peers, its tokens gradually migrate to them while those peers adapt to the redirected inputs, leaving the redundant expert increasingly inactive. Conversely, when other experts cannot adequately substitute for its role, the resulting rise in $\mathcal{L}_{\mathrm{CE}}$ counteracts the routing penalty to retain its traffic. A high routing cost thus prompts an expert to relinquish transferable workloads without dictating its removal, allowing irreplaceability to emerge implicitly while all experts remain available.  In this way, unlike conventional \emph{prune-then-adapt} schemes, LORE follows an \emph{adapt-before-prune} paradigm.

Finally, although expert-level load balancing is commonly used under expert parallelism (EP) to prevent device stragglers, pre-pruning adaptation requires relatively little training and enforcing uniform loads directly opposes expert concentration. We therefore omit this regularizer in our main non-EP experiments and present a large-scale EP variant with compatible load balancing in the appendix.

\subsection{Popularity-Guided Cost Assignment and Dynamic Updating}
\label{sec:routing-cost}

\paragraph{Assigning costs through popularity.}
The mechanism in Section~\ref{sec:routing-regularization} requires differentiated costs, raising a natural question: which experts should be cheaper to use? Since \emph{popularity} is directly observable, we use it to establish an explicit preference by assigning lower costs to more frequently selected experts. This choice encourages consolidation around the model's existing routing pattern, avoiding unnecessary redistribution toward an arbitrarily chosen expert pool. Popularity thus guides where workloads are encouraged to move, while joint adaptation determines how successfully those workloads can be transferred.

Specifically, within each layer $l$, we rank the $E_l$ experts in descending order of their observed Top-$k_l$ assignment counts. Let $r_{l,i}\in\{0,\ldots,E_l-1\}$ denote the rank of expert $i$, where $r_{l,i}=0$ corresponds to the most frequently selected expert. We assign the cosine-shaped routing cost
\begin{equation}
c_{l,i} = \frac{1}{2}\left[1-\cos\left(\frac{\pi r_{l,i}}{E_l-1}\right)\right].
\label{eq:lore-cost}
\end{equation}
This mapping normalizes popularity ranks to $[0,1]$, independent of raw activation counts, yielding gentler differences near both ends of the ranking and steeper differences in the middle.

\paragraph{Updating costs as workloads evolve.}
Joint adaptation continuously reshapes expert usage: redundant experts lose traffic as peers absorb their workloads, whereas experts with hard-to-replace roles retain or even expand their shares under task gradients. As expert workloads evolve, keeping the routing costs fixed throughout training would continue unduly penalizing experts that have grown to handle increasing traffic, while still favoring initially popular experts whose workloads have dwindled.

To track these shifts, we initialize $c_{l,i}$ via Eq.~\eqref{eq:lore-cost} at step $s_0$ using the Top-$k_l$ counts accumulated over the initial task-only phase, and thereafter refresh $c_{l,i}$ every $R$ steps using counts from the preceding $R$-step window. This forms a constructive feedback loop: differentiated costs drive task-guided redistribution, and the updated usage refines the subsequent cost ranking, progressively aligning explicit expert popularity with implicit irreplaceability.

\begin{figure}[t]
    \centering
    \includegraphics[trim=8 11 5 10,clip,width=0.9\linewidth]{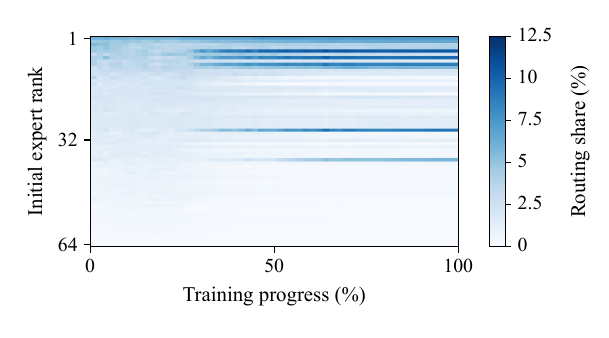}
    \caption{Expert routing dynamics in Layer~8 of OLMoE-7B during MedMCQA fine-tuning with LORE, with experts ordered by initial popularity (distinct from the periodically refreshed training-time ranking). Once regularization begins (after 20\% of training), traffic concentrates onto fewer experts while exhibiting clear rank crossovers: several initially popular experts fade, whereas specific initially less-used experts gain traffic (see Appendix~\ref{app:expert_routing} for multi-model analyses).}
    \label{fig:lore-routing-heatmap}
\end{figure}

Figure~\ref{fig:lore-routing-heatmap} visualizes these dynamics under a fixed display order sorted by initial popularity. Beyond overall concentration onto fewer experts, several initially popular experts gradually fade as their overlapping workloads are absorbed, while certain initially less-used experts gain traffic and rise in prominence, confirming that LORE does not merely amplify initial frequency rankings.

\subsection{Usage-Based Expert Pruning}
\label{sec:lore-pruning}
Once adaptation completes, expert usage can more faithfully reflect the model's reliance on each expert, as transferable workloads have already been redistributed and absorbed. As shown in Figure~\ref{fig:expert-routing-distribution}, the lowest-ranked experts now indeed carry negligible traffic and have become largely dispensable, while the model has already adapted to operating effectively without relying heavily on them,  allowing us to prune experts directly by final usage.

Specifically, we accumulate Top-$k_l$ assignment counts $H_{l,i}$ for each expert $i$ in layer $l$ over a set of training samples and normalize them within the layer:
\begin{equation}
f_{l,i} = \frac{H_{l,i}}{\sum_{j=1}^{E_l}H_{l,j}}.
\label{eq:lore-pruning-share}
\end{equation}
Given a target pruning ratio $\gamma$, we remove the $B=\lfloor\gamma\sum_{l=1}^{L} E_l\rfloor$ experts with the smallest shares $f_{l,i}$ across all layers, while keeping at least $k_l$ experts per layer. Rather than pruning every layer by the same fraction, this global ranking lets the budget vary across depth, removing more experts in layers where traffic has concentrated onto a smaller subset and fewer in layers where usage remains spread out.

Along with the removed experts, their corresponding router rows are also eliminated. At inference, each layer simply applies standard Top-$k_l$ routing and weight renormalization over its remaining experts, as the routing costs and $\mathcal{L}_{\mathrm{route}}$ are used only during training. Algorithm~\ref{alg:LORE} summarizes the complete adaptation and pruning procedure.

\section{Experiments}
\label{sec:experiments}

\begin{table*}[t]
\centering
\caption{Results of OLMoE-7B and Qwen3-30B across four domains. Scores are reported on a 0--1 scale. Average is the unweighted mean of the seven benchmark scores. Compression denotes the target reduction in routed-expert parameters,
rather than total model parameters.
Baseline denotes the uncompressed Standard-SFT model.}
\label{tab:main_results}
\footnotesize
\setlength{\tabcolsep}{2pt}
\renewcommand{\arraystretch}{1.0}
\begin{adjustbox}{width=\linewidth}
\begin{tabular}{@{}lllrrrrrrrr@{}}
\toprule
\multirow{2}{*}{LLM} & \multirow{2}{*}{Compression} & \multirow{2}{*}{Method}
& \multicolumn{2}{c}{Code Generation}
& \multicolumn{2}{c}{Instruction Following}
& \multicolumn{1}{c}{Medical QA}
& \multicolumn{2}{c}{Mathematical Reasoning}
& \multirow{2}{*}{Average} \\
\cmidrule(lr){4-5}\cmidrule(lr){6-7}\cmidrule(lr){8-8}\cmidrule(lr){9-10}
& & & HumanEval+ & MBPP+ & \shortstack{IFEval}
& \shortstack{Multi-IF} & MedMCQA & GSM8K & MATH-500 & \\
\midrule
\multirow{13}{*}{OLMoE-7B}
& & Baseline & 0.274 & 0.267 & 0.336 & 0.304 & 0.532 & 0.216 & 0.066 & 0.285 \\
\cmidrule(l){2-11}
& \multirow{6}{*}{25\%}
& DiEP & 0.073 & 0.130 & 0.264 & 0.242 & 0.466 & 0.014 & 0.014 & 0.172 \\
& & REAP & 0.274 & 0.235 & 0.294 & 0.275 & 0.509 & \textbf{0.218} & 0.052 & 0.265 \\
\addlinespace[2pt]
& & MoBE & 0.177 & 0.217 & 0.305 & 0.245 & 0.516 & 0.115 & 0.034 & 0.230 \\
& & HC-SMoE & 0.146 & 0.206 & 0.320 & 0.249 & 0.443 & 0.024 & 0.030 & 0.203 \\
& & MoE-Slimming & 0.226 & \textbf{0.267} & 0.272 & \textbf{0.287} & 0.519 & 0.063 & 0.054 & 0.241 \\
\addlinespace[2pt]
& & LORE (ours) & \textbf{0.287} & 0.249 & \textbf{0.323} & 0.258 & \textbf{0.530} & 0.194 & \textbf{0.070} & \textbf{0.273} \\
\cmidrule(l){2-11}
& \multirow{6}{*}{50\%}
& DiEP & 0.000 & 0.000 & 0.094 & 0.117 & 0.319 & 0.009 & 0.010 & 0.078 \\
& & REAP & 0.024 & 0.034 & 0.194 & 0.139 & 0.421 & 0.034 & 0.028 & 0.125 \\
\addlinespace[2pt]
& & MoBE & 0.000 & 0.000 & 0.133 & 0.173 & 0.359 & 0.000 & 0.000 & 0.095 \\
& & HC-SMoE & 0.232 & \textbf{0.267} & 0.233 & 0.188 & 0.356 & 0.001 & 0.008 & 0.184 \\
& & MoE-Slimming & 0.207 & 0.228 & 0.261 & \textbf{0.262} & 0.434 & 0.062 & 0.032 & 0.212 \\
\addlinespace[2pt]
& & LORE (ours) & \textbf{0.262} & 0.238 & \textbf{0.292} & 0.250 & \textbf{0.517} & \textbf{0.143} & \textbf{0.044} & \textbf{0.249} \\
\midrule
\multirow{13}{*}{\shortstack{Qwen3-30B}}
&  & Baseline & 0.805 & 0.733 & 0.499 & 0.515 & 0.736 & 0.939 & 0.764 & 0.713 \\
\cmidrule(l){2-11}
& \multirow{6}{*}{25\%}
& DiEP & 0.750 & 0.656 & 0.281 & 0.245 & 0.696 & 0.922 & 0.706 & 0.608 \\
& & REAP & 0.799 & \textbf{0.725} & 0.481 & 0.488 & 0.736 & 0.933 & \textbf{0.776} & 0.705 \\
\addlinespace[2pt]
& & MoBE & 0.774 & 0.712 & 0.481 & 0.459 & 0.723 & 0.927 & 0.396 & 0.639 \\
& & HC-SMoE & 0.774 & 0.685 & \textbf{0.495} & 0.488 & 0.526 & 0.918 & 0.732 & 0.660 \\
& & MoE-Slimming & 0.726 & 0.690 & 0.479 & 0.507 & 0.739 & 0.624 & 0.328 & 0.585 \\
\addlinespace[2pt]
& & LORE (ours) & \textbf{0.805} & 0.714 & 0.490 & \textbf{0.513} & \textbf{0.745} & \textbf{0.938} & 0.768 & \textbf{0.710} \\
\cmidrule(l){2-11}
& \multirow{6}{*}{50\%}
& DiEP & 0.628 & 0.550 & 0.301 & 0.250 & 0.620 & 0.882 & 0.572 & 0.543 \\
& & REAP & 0.780 & 0.680 & 0.403 & 0.454 & 0.711 & 0.923 & \textbf{0.744} & 0.671 \\
\addlinespace[2pt]
& & MoBE & 0.305 & 0.368 & 0.194 & 0.226 & 0.436 & 0.762 & 0.326 & 0.374 \\
& & HC-SMoE & 0.506 & 0.524 & 0.360 & 0.352 & 0.408 & 0.735 & 0.454 & 0.477 \\
& & MoE-Slimming & 0.701 & 0.661 & 0.423 & 0.442 & 0.729 & 0.594 & 0.334 & 0.555 \\
\addlinespace[2pt]
& & LORE (ours) & \textbf{0.787} & \textbf{0.696} & \textbf{0.457} & \textbf{0.460} & \textbf{0.740} & \textbf{0.925} & 0.730 & \textbf{0.685} \\
\bottomrule
\end{tabular}
\end{adjustbox}
\end{table*}

\subsection{Experimental Settings}
\label{sec:experimental_settings}

\paragraph{Models and Tasks.}
Our main experiments use the pretrained base checkpoints of OLMoE-7B~\citep{muennighoff2025olmoe} and Qwen3-30B~\citep{yang2025qwen3}.
OLMoE-7B has 16 sparse MoE layers with 64 routed experts per layer, whereas Qwen3-30B has 48 layers with 128 routed experts per layer; both activate eight experts per token.
We fine-tune a separate model for each of four domains.
For code generation, we train on Evol-CodeAlpaca~\citep{tam2023evolcodealpaca,luo2023wizardcoder} and evaluate pass@1 on HumanEval+ and MBPP+~\citep{liu2023evalplus}.
For mathematical reasoning, we train on Tulu-3-SFT-Personas-Math~\citep{allenai2024personasmath} and evaluate answer accuracy on GSM8K~\citep{cobbe2021gsm8k} and MATH-500~\citep{lightman2023letsverify}.
For medical question answering, we train on MedMCQA~\citep{pal2022medmcqa} and report validation-set accuracy.
For instruction following, we train on WildChat~\citep{zhao2024wildchat} and evaluate with the rule-based evaluators of IFEval~\citep{zhou2023ifeval} and Multi-IF~\citep{he2024multiif}.
Exact checkpoint identifiers and evaluation protocols are provided in Appendix~\ref{app:experimental_details}.
Additional experiments on GLM-4.5-Air~\citep{glmteam2025glm45} with expert parallelism and on continued training are reported in Appendix~\ref{app:large-model} and Appendix~\ref{app:Experiments on Continued Training}, respectively.

\paragraph{Training and Pruning.}
We train Standard-SFT and LORE for one epoch using AdamW in BF16 on eight GPUs with 96\,GB HBM each.
The two conditions share the model-specific learning rate, learning-rate schedule, and warmup settings; Standard-SFT optimizes the task cross-entropy alone.
For LORE, the first 20\% of training is task-only, and the routing counts collected during this phase initialize the expert rankings.
We then calibrate $\lambda$ on eight global training batches to obtain an initial loss ratio $\lambda\mathcal{L}_{\mathrm{route}}/\mathcal{L}_{\mathrm{CE}}=\rho$, with default $\rho=0.1$, and keep $\lambda$ fixed thereafter.
The routing regularizer is introduced with a half-cosine ramp over the next 10\% of training, with expert rankings refreshed every 100 optimizer steps.
After training, we prune experts globally using layer-normalized routing counts accumulated over the final 100 steps, avoiding an additional calibration pass.
The main experiments remove 25\% or 50\% of routed experts while retaining the original Top-8 routing.

\paragraph{Comparison Methods.}
We compare LORE with five representative MoE compression methods:
DiEP~\citep{bai2025diep}, REAP~\citep{lasby2026reap},
MoE-Slimming~\citep{ding2026moeslimming},
MoBE~\citep{chen2025mobe}, and HC-SMoE~\citep{chen2025hcsmoe}.
All competing methods are applied to the corresponding domain-specific
Standard-SFT checkpoint using in-domain training data.
For methods that do not remove whole experts, we match the reduction
in routed-expert parameters to the corresponding expert-pruning budget.
We adapt their public implementations to the evaluated architectures
and follow their method-specific configurations, using the DoRA-adapted
variant of MoBE.
Uncompressed Standard-SFT serves as the reference.

\subsection{Main Results and Analysis}
\label{sec:task_performance}

Table~\ref{tab:main_results} compares LORE with five compression baselines across seven benchmarks spanning four domains, with a separate model fine-tuned per domain.
LORE achieves the highest unweighted average score on both architectures at both compression ratios.
At 25\% compression, LORE remains close to uncompressed Standard-SFT in average score on both OLMoE-7B (0.273 vs.\ 0.285) and Qwen3-30B (0.710 vs.\ 0.713).

LORE's advantage widens substantially at 50\% compression.
Under this stricter budget, several baselines degrade sharply on OLMoE-7B across code generation and mathematical reasoning; in severe cases, DiEP and MoBE generate malformed, non-executable code that yields zero pass@1 on HumanEval+ and MBPP+.
In contrast, LORE avoids such collapse across all four domains, ranking first on five of the seven benchmarks on OLMoE-7B and six of the seven on Qwen3-30B.
Overall, LORE exceeds the strongest baseline in average score by 3.7 percentage points on OLMoE-7B (over MoE-Slimming) and 1.4 points on Qwen3-30B (over REAP), while retaining over 96\% of the uncompressed Qwen3-30B average.
This wider margin at 50\% compression supports adapting the router and experts to redistributed workloads before pruning.

\begin{figure}[t]
  \centering
  \begin{subfigure}[t]{0.47\linewidth}
    \centering
    \includegraphics[trim=4 6 2 2,clip,width=\linewidth]{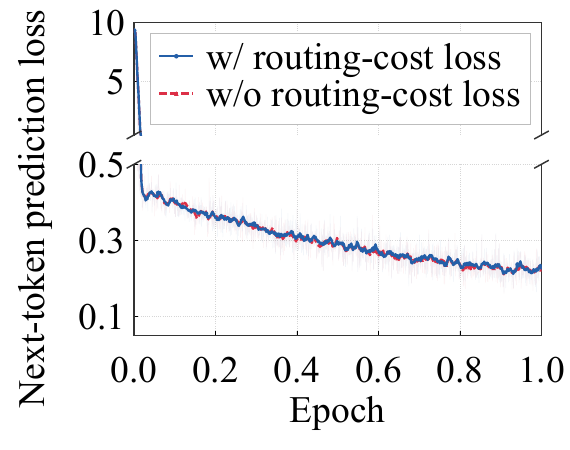}
    \caption{OLMoE-7B.}
    \label{fig:olmoe-medical-next-token-loss}
  \end{subfigure}
  \hfill
  \begin{subfigure}[t]{0.47\linewidth}
    \centering
    \includegraphics[trim=4 6 2 2,clip,width=\linewidth]{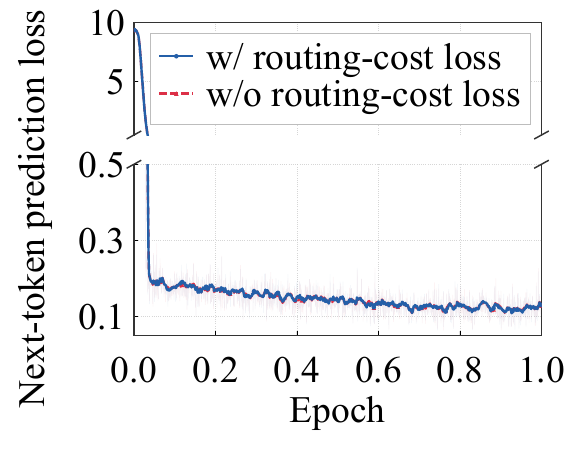}
    \caption{Qwen3-30B.}
    \label{fig:qwen-medical-next-token-loss}
  \end{subfigure}
  \caption{Task cross-entropy during MedMCQA fine-tuning with LORE (w/ routing-cost loss) and Standard-SFT (w/o routing-cost loss).}
  \label{fig:medical-next-token-loss}
\end{figure}

\paragraph{Task-Loss Convergence.}
Figure~\ref{fig:medical-next-token-loss} compares the task cross-entropy of LORE and Standard-SFT during MedMCQA fine-tuning.
On both OLMoE-7B and Qwen3-30B, LORE closely tracks Standard-SFT throughout training, even after routing-cost regularization ramps up past the 20\% task-only phase, and reaches a comparable final loss, confirming that routing concentration does not impede task optimization.

\begin{figure}[t]
  \centering
  \begin{subfigure}[t]{0.47\linewidth}
    \centering
    \includegraphics[trim=2 1 4 0,clip,width=\linewidth]{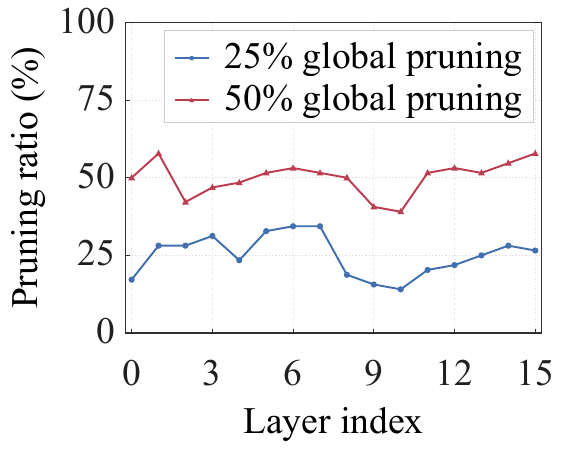}
    \caption{OLMoE-7B.}
    \label{fig:math-layer-compression-olmoe}
  \end{subfigure}
  \hfill
  \begin{subfigure}[t]{0.47\linewidth}
    \centering
    \includegraphics[trim=2 1 4 0,clip,width=\linewidth]{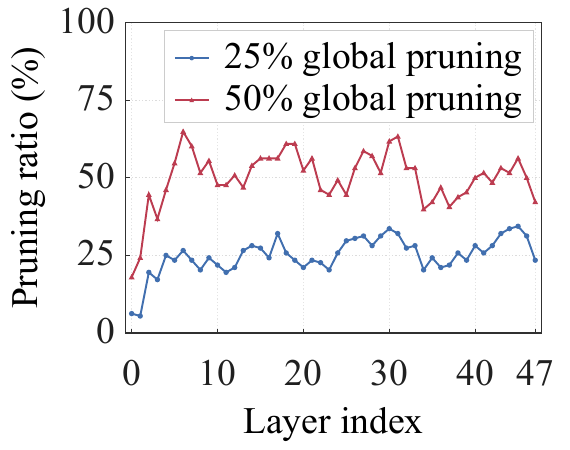}
    \caption{Qwen3-30B.}
    \label{fig:qwen-medical-layer-compression-qwen}
  \end{subfigure}
  \caption{Layer-wise expert pruning after fine-tuning on Tulu-3-SFT-Personas-Math, under global budgets of 25\% and 50\% of routed experts. Layer indices are zero-based.}
  \label{fig:layerwise_compression}
\end{figure}

\paragraph{Layer-wise Compression.}
Figure~\ref{fig:layerwise_compression} shows the layer-wise pruning ratios after mathematical-domain fine-tuning under 25\% and 50\% global budgets.
Pruning ratios vary markedly across depth while following consistent trends across budgets, such as retaining most experts in the earliest layers of Qwen3-30B.
Rather than enforcing a uniform per-layer quota, global selection allocates pruning according to post-adaptation usage; see the appendix for cross-task profiles.

\subsection{Ablation Study}

\begin{figure}[t]
  \centering
  \includegraphics[trim=6 3 6 10,clip,width=\linewidth]{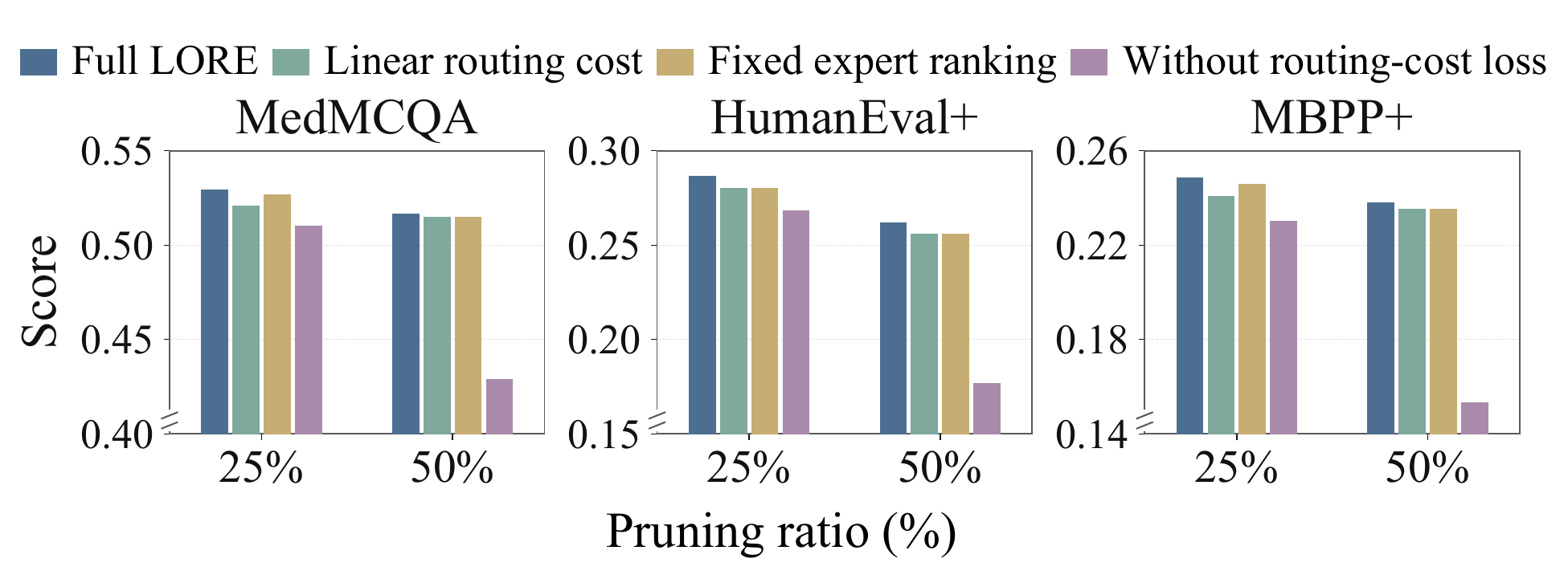}
  \caption{Ablations of routing regularization, cost shape, and ranking updates on OLMoE-7B, evaluated at 25\% and 50\% routed-expert pruning.}
  \label{fig:component_ablation}
\end{figure}

\paragraph{Contribution of Individual Components.}
\label{sec:component_ablation}
Figure~\ref{fig:component_ablation} evaluates the contributions of LORE's components on OLMoE-7B across MedMCQA, HumanEval+, and MBPP+.
Under the same usage-based pruning rule, we compare full LORE with three ablated variants: removing routing-cost regularization and directly pruning Standard-SFT, replacing the cosine cost with a linear rank cost, and keeping the expert ranking fixed after the initial task-only phase.

Removing routing-cost regularization substantially degrades post-pruning performance, particularly at 50\% pruning.
On MedMCQA, LORE's advantage over Standard-SFT grows from 0.34 percentage points before pruning to 8.75 points at 50\% pruning.
HumanEval+ and MBPP+ likewise exhibit a larger gap at 50\% than at 25\% pruning.
These results show that routing-cost regularization primarily improves tolerance to expert removal rather than merely increasing unpruned accuracy.

While routing-cost regularization yields the largest gains, cosine cost shaping and dynamic ranking updates also improve post-pruning performance.
Full LORE outperforms both the linear-cost and fixed-ranking variants across all three benchmarks at both pruning ratios, supporting the effectiveness of both design choices.
Additional ablations on pruning-budget allocation and importance scoring are reported in Appendix~\ref{app:medmcqa-pruning}.

\begin{figure}[t]
  \centering
  \includegraphics[trim=2 2 10 0,clip,width=\linewidth]{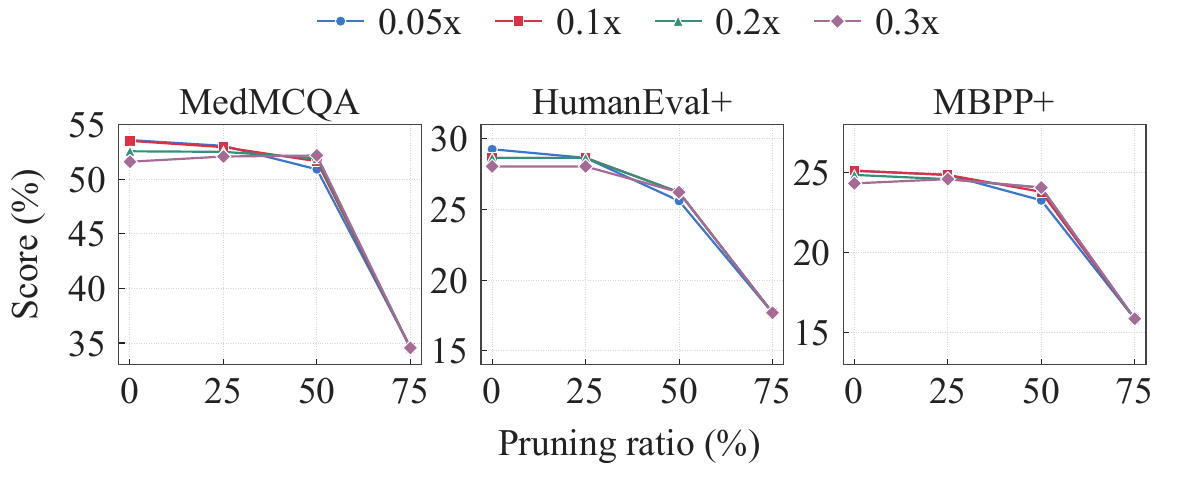}
  \caption{Sensitivity to the initial regularization-to-task loss ratio $\rho\in\{0.05,0.1,0.2,0.3\}$ on OLMoE-7B across three benchmarks and four pruning ratios.}
  \label{fig:medical_sensitivity}
\end{figure}

\paragraph{Sensitivity to Regularization Strength.}
Figure~\ref{fig:medical_sensitivity} evaluates sensitivity to the initial regularization-to-task loss ratio $\rho\in\{0.05,0.1,0.2,0.3\}$ on OLMoE-7B across MedMCQA, HumanEval+, and MBPP+.
Up to 50\% pruning, all four settings yield closely aligned scores across this sixfold range, showing that the default $\rho=0.1$ performs reliably without per-domain tuning.
At 75\% pruning, all configurations drop markedly while remaining tightly grouped, indicating that accuracy is governed primarily by the pruning budget rather than $\rho$.

\section{Conclusion}

We presented LORE, a framework for MoE compression that proactively makes experts dispensable through adaptation before pruning.
To reconcile expert \emph{irreplaceability} and \emph{popularity} during fine-tuning, LORE assigns differentiated routing costs across experts, updates them periodically from activation frequencies, and minimizes expected routing cost alongside the task loss.
This process consolidates transferable workloads onto adapting peers while preserving hard-to-replace functionality, enabling global usage-based pruning afterward without altering standard MoE inference.
Across seven benchmarks spanning four domains on OLMoE-7B and Qwen3-30B, LORE achieves the highest average score at both 25\% and 50\% compression, and ablations confirm that routing-cost regularization improves pruning tolerance without impeding task convergence.

\clearpage
\bibliographystyle{plainnat}
\bibliography{references}

@inproceedings{shazeer2017moe,
  author = {Noam Shazeer and Azalia Mirhoseini and Krzysztof Maziarz and Andy Davis and Quoc Le and Geoffrey Hinton and Jeff Dean},
  title = {{Outrageously Large Neural Networks: The Sparsely-Gated Mixture-of-Experts Layer}},
  booktitle = {International Conference on Learning Representations},
  year = {2017}
}

@article{yang2025qwen3,
  author = {An Yang and Anfeng Li and Baosong Yang and others},
  title = {{Qwen3 Technical Report}},
  journal = {arXiv preprint arXiv:2505.09388},
  year = {2025}
}

@article{glmteam2025glm45,
  author = {{GLM-4.5 Team} and Aohan Zeng and Xin Lv and others},
  title = {{GLM-4.5: Agentic, Reasoning, and Coding (ARC) Foundation Models}},
  journal = {arXiv preprint arXiv:2508.06471},
  year = {2025}
}

@inproceedings{koishekenov2023memory,
  author = {Yeskendir Koishekenov and Alexandre Berard and Vassilina Nikoulina},
  title = {{Memory-efficient NLLB-200: Language-specific Expert Pruning of a Massively Multilingual Machine Translation Model}},
  booktitle = {Proceedings of the 61st Annual Meeting of the Association for Computational Linguistics (Volume 1: Long Papers)},
  year = {2023}
}

@inproceedings{lasby2026reap,
  author = {Mike Lasby and Ivan Lazarevich and Nish Sinnadurai and Sean Lie and Yani Ioannou and Vithursan Thangarasa},
  title = {{REAP the Experts: Why Pruning Prevails for One-Shot MoE compression}},
  booktitle = {International Conference on Learning Representations},
  year = {2026}
}

@inproceedings{li2024merge,
  author = {Pingzhi Li and Zhenyu Zhang and Prateek Yadav and Yi-Lin Sung and Yu Cheng and Mohit Bansal and Tianlong Chen},
  title = {{Merge, Then Compress: Demystify Efficient SMoE with Hints from Its Routing Policy}},
  booktitle = {International Conference on Learning Representations},
  year = {2024}
}

@inproceedings{chen2025hcsmoe,
  author = {I-Chun Chen and Hsu-Shen Liu and Wei-Fang Sun and Chen-Hao Chao and Yen-Chang Hsu and Chun-Yi Lee},
  title = {{Retraining-free Merging of Sparse MoE via Hierarchical Clustering}},
  booktitle = {Proceedings of the 42nd International Conference on Machine Learning},
  year = {2025}
}

@inproceedings{bai2025diep,
  author = {Sikai Bai and Haoxi Li and Jie Zhang and Zicong Hong and Song Guo},
  title = {{DiEP: Adaptive Mixture-of-Experts Compression through Differentiable Expert Pruning}},
  booktitle = {Advances in Neural Information Processing Systems},
  year = {2025}
}

@inproceedings{ding2026moeslimming,
  author = {Yifu Ding and Jiacheng Wang and Ge Yang and Yongcheng Jing and Jinyang Guo and Xianglong Liu and Dacheng Tao},
  title = {{Attribution-Guided and Coverage-Maximized Pruning for Structural MoE Compression}},
  booktitle = {Proceedings of the 43rd International Conference on Machine Learning},
  year = {2026}
}

@inproceedings{muennighoff2025olmoe,
  author = {Niklas Muennighoff and Luca Soldaini and Dirk Groeneveld and Kyle Lo and Jacob Morrison and Sewon Min and Weijia Shi and Pete Walsh and {\O}yvind Tafjord and Nathan Lambert and Yuling Gu and Shane Arora and Akshita Bhagia and Dustin Schwenk and David Wadden and Alexander Wettig and Binyuan Hui and Tim Dettmers and Douwe Kiela and Ali Farhadi and Noah A. Smith and Pang Wei Koh and Amanpreet Singh and Hannaneh Hajishirzi},
  title = {{OLMoE: Open Mixture-of-Experts Language Models}},
  booktitle = {International Conference on Learning Representations},
  year = {2025}
}

@inproceedings{pal2022medmcqa,
  author = {Ankit Pal and Logesh Kumar Umapathi and Malaikannan Sankarasubbu},
  title = {{MedMCQA: A Large-scale Multi-Subject Multi-Choice Dataset for Medical domain Question Answering}},
  booktitle = {Proceedings of the Conference on Health, Inference, and Learning},
  year = {2022}
}

@inproceedings{gu2025d2moe,
  author = {Hao Gu and Wei Li and Lujun Li and Qiyuan Zhu and Mark Lee and Shengjie Sun and Wei Xue and Yike Guo},
  title = {{Delta Decompression for MoE-based LLMs Compression}},
  booktitle = {Proceedings of the 42nd International Conference on Machine Learning},
  year = {2025}
}

@inproceedings{chen2025mobe,
  author = {Xiaodong Chen and Mingming Ha and Zhenzhong Lan and Jing Zhang and Jianguo Li},
  title = {{MoBE: Mixture-of-Basis-Experts for Compressing MoE-based LLMs}},
  booktitle = {International Conference on Learning Representations},
  year = {2026}
}

@misc{tam2023evolcodealpaca,
  author = {{theblackcat102}},
  title = {{Evol-CodeAlpaca-v1}},
  howpublished = {Hugging Face dataset},
  year = {2023}
}

@article{luo2023wizardcoder,
  author = {Ziyang Luo and Can Xu and Pu Zhao and Qingfeng Sun and Xiubo Geng and Wenxiang Hu and Chongyang Tao and Jing Ma and Qingwei Lin and Daxin Jiang},
  title = {{WizardCoder: Empowering Code Large Language Models with Evol-Instruct}},
  journal = {arXiv preprint arXiv:2306.08568},
  year = {2023}
}

@misc{allenai2024personasmath,
  author = {{Allen Institute for AI}},
  title = {{Tulu-3-SFT-Personas-Math}},
  howpublished = {Hugging Face dataset},
  year = {2024}
}

@inproceedings{zhao2024wildchat,
  author = {Wenting Zhao and Xiang Ren and Jack Hessel and Claire Cardie and Yejin Choi and Yuntian Deng},
  title = {{WildChat: 1M ChatGPT Interaction Logs in the Wild}},
  booktitle = {International Conference on Learning Representations},
  year = {2024}
}

@inproceedings{liu2023evalplus,
  author = {Jiawei Liu and Chunqiu Steven Xia and Yuyao Wang and Lingming Zhang},
  title = {{Is Your Code Generated by ChatGPT Really Correct? Rigorous Evaluation of Large Language Models for Code Generation}},
  booktitle = {Advances in Neural Information Processing Systems},
  year = {2023}
}

@article{cobbe2021gsm8k,
  author = {Karl Cobbe and Vineet Kosaraju and Mohammad Bavarian and Mark Chen and Heewoo Jun and Lukasz Kaiser and Matthias Plappert and Jerry Tworek and Jacob Hilton and Reiichiro Nakano and Christopher Hesse and John Schulman},
  title = {{Training Verifiers to Solve Math Word Problems}},
  journal = {arXiv preprint arXiv:2110.14168},
  year = {2021}
}

@article{lightman2023letsverify,
  author = {Hunter Lightman and Vineet Kosaraju and Yura Burda and Harri Edwards and Bowen Baker and Teddy Lee and Jan Leike and John Schulman and Ilya Sutskever and Karl Cobbe},
  title = {{Let's Verify Step by Step}},
  journal = {arXiv preprint arXiv:2305.20050},
  year = {2023}
}

@article{zhou2023ifeval,
  author = {Jeffrey Zhou and Tianjian Lu and Swaroop Mishra and Siddhartha Brahma and Sujoy Basu and Yi Luan and Denny Zhou and Le Hou},
  title = {{Instruction-Following Evaluation for Large Language Models}},
  journal = {arXiv preprint arXiv:2311.07911},
  year = {2023}
}

@article{he2024multiif,
  author = {Yun He and Di Jin and Chaoqi Wang and Chloe Bi and Karishma Mandyam and Hejia Zhang and Chen Zhu and Ning Li and Tengyu Xu and Hongjiang Lv and Shruti Bhosale and Chenguang Zhu and Karthik Abinav Sankararaman and Eryk Helenowski and Melanie Kambadur and Aditya Tayade and Hao Ma and Han Fang and Sinong Wang},
  title = {{Multi-IF: Benchmarking LLMs on Multi-Turn and Multilingual Instructions Following}},
  journal = {arXiv preprint arXiv:2410.15553},
  year = {2024}
}

@article{muzio2024seermoe,
  author = {Alexandre Muzio and Alex Sun and Churan He},
  title = {{SEER-MoE: Sparse Expert Efficiency through Regularization for Mixture-of-Experts}},
  journal = {arXiv preprint arXiv:2404.05089},
  year = {2024}
}

@inproceedings{lu2024notallexpertsar,
  author = {Xudong Lu and Qi Liu and Yuhui Xu and Aojun Zhou and Siyuan Huang and Bo Zhang and Junchi Yan and Hongsheng Li},
  title = {{Not All Experts are Equal: Efficient Expert Pruning and Skipping for Mixture-of-Experts Large Language Models}},
  booktitle = {Proceedings of the 62nd Annual Meeting of the Association for Computational Linguistics (Volume 1: Long Papers)},
  year = {2024}
}

@article{hyeon2026routercalibration,
  author = {Sieun Hyeon and Jaeyoung Do},
  title = {{Is Retraining-Free Enough? The Necessity of Router Calibration for Efficient MoE Compression}},
  journal = {arXiv preprint arXiv:2603.02217},
  year = {2026}
}

@inproceedings{li2026submoe,
  author = {Lujun Li and Qiyuan Zhu and Jiacheng Wang and Xiaoyu Qin and Wei Li and Hao Gu and Sirui Han and Yike Guo},
  title = {{Sub-MoE: Efficient Mixture-of-Expert LLMs Compression via Subspace Expert Merging}},
  booktitle = {Proceedings of the AAAI Conference on Artificial Intelligence},
  year = {2026}
}

@article{he2024efficientmoe,
  author = {Shwai He and Daize Dong and Liang Ding and Ang Li},
  title = {{Towards Efficient Mixture of Experts: A Holistic Study of Compression Techniques}},
  journal = {arXiv preprint arXiv:2406.02500},
  year = {2024}
}

@misc{openai2026gpt55,
  author = {{OpenAI}},
  title = {{GPT-5.5 System Card}},
  howpublished = {OpenAI System Card},
  year = {2026}
}

@misc{qwen2026qwen35,
  author = {{Qwen Team}},
  title = {{Qwen3.5: Towards Native Multimodal Agents}},
  howpublished = {Qwen Blog},
  year = {2026}
}

@misc{meta2025llama4,
  author = {{Meta}},
  title = {{Llama 4 Model Card}},
  howpublished = {GitHub repository},
  year = {2025}
}

@article{deepseek2026deepseekv4,
  author = {{DeepSeek-AI}},
  title = {{DeepSeek-V4: Towards Highly Efficient Million-Token Context Intelligence}},
  journal = {arXiv preprint arXiv:2606.19348},
  year = {2026}
}

@article{glm5team2026glm5,
  author = {{GLM-5-Team}},
  title = {{GLM-5: from Vibe Coding to Agentic Engineering}},
  journal = {arXiv preprint arXiv:2602.15763},
  year = {2026}
}

@misc{zai2026glm53,
  author = {{Z.ai}},
  title = {{GLM-5.3: Model Configuration}},
  howpublished = {Hugging Face model repository},
  year = {2026}
}

@misc{nvidia_a40,
  author = {{NVIDIA}},
  title = {{NVIDIA A40: Powerful Data Center GPU For Visual Computing}},
  howpublished = {NVIDIA Datasheet},
  year = {2022}
}

@misc{nvidia_hopper,
  author = {{NVIDIA}},
  title = {{NVIDIA Hopper Architecture In-Depth}},
  howpublished = {NVIDIA Technical Blog},
  year = {2022}
}

@inproceedings{zhao2024gradient,
  author = {Yang Zhao and Hao Zhang and Xiuyuan Hu},
  title = {{When Will Gradient Regularization Be Harmful?}},
  booktitle = {Proceedings of the 41st International Conference on Machine Learning},
  year = {2024}
}

\clearpage
\onecolumn
\beginappendix
\section{Additional Experimental Details}
\label{app:experimental_details}

\paragraph{Implementation.}
Throughout this paper, OLMoE-7B, Qwen3-30B, and GLM-4.5-Air refer to the pretrained base checkpoints \texttt{allenai/OLMoE-1B-7B-0924}, \texttt{Qwen/Qwen3-30B-A3B-Base}, and \texttt{zai-org/GLM-4.5-Air-Base}, respectively.
For both Standard-SFT and LORE, we follow each model's official fine-tuning configuration for the learning rate, learning-rate schedule, and warmup. LORE differs from Standard-SFT only by the addition of the proposed routing-cost regularization.
In the default LORE configuration ($\rho=0.1$), the coefficient $\lambda$ is calibrated at step $s_0$ on eight global batches from the training split and is then held fixed.
Expert rankings are updated every $R=100$ optimizer steps after initialization, and post-adaptation expert selection uses layer-normalized Top-$k_l$ routing counts collected over the final 100 training steps.
All competing baselines follow their official configurations on in-domain data, with MoBE~\citep{chen2025mobe} evaluated using its DoRA-adapted variant.

\paragraph{Model Size and Memory Footprint.}
Table~\ref{tab:model_size_memory} summarizes the reductions in model size and BF16 weight storage, with non-expert layers unchanged.

\begin{table}[h]
  \centering
  \caption{Total parameter counts and BF16 weight storage before and after routed-expert pruning.}
  \label{tab:model_size_memory}
  \small
  \setlength{\tabcolsep}{4pt}
  \begin{tabular}{@{}lrrr@{}}
    \toprule
    Model & \shortstack{Pruned\\experts (\%)} & \shortstack{Parameters\\(B)} & \shortstack{BF16 weights\\(GiB)} \\
    \midrule
    OLMoE-7B & 0  & 6.92 & 12.9 \\
             & 25 & 5.31 & 9.9  \\
             & 50 & 3.70 & 6.9  \\
    \midrule
    Qwen3-30B & 0  & 30.53 & 56.9 \\
              & 25 & 23.28 & 43.4 \\
              & 50 & 16.03 & 29.9 \\
    \bottomrule
  \end{tabular}
\end{table}

\paragraph{Generation Settings.}
For code generation and mathematical reasoning, we follow \citet{lasby2026reap} and use greedy decoding with one completion per problem and a nominal maximum of 16,384 new tokens.
This budget accommodates potentially verbose responses rather than imposing a short fixed cutoff, while the effective output length remains bounded by each model's native context window after accounting for the input.
For instruction following, we use greedy decoding with up to 4,096 new tokens for IFEval, and sampling with temperature 0.6, top-$p$ 0.9, and up to 1,024 new tokens per turn for Multi-IF.
Each prompt or turn receives one response.

\paragraph{Evaluation Protocols.}
Code generation is evaluated with EvalPlus~\citep{liu2023evalplus}, reporting pass@1 on the combined original and additional tests after code sanitization.
Mathematical reasoning uses step-by-step prompts, with MATH-500 additionally requesting a boxed final answer, and answer extraction and matching are performed using the EvalScope-based scoring pipeline.
Mathematical and instruction-following inputs use each checkpoint's chat template with thinking disabled where supported.
IFEval reports prompt-level strict accuracy.
For Multi-IF, we report prompt-level loose accuracy, computed by pooling all evaluation samples across the eight languages at each turn and then averaging the resulting accuracies across turns.
Later turns use the same model's own preceding responses as conversation history.
MedMCQA is evaluated using the Language Model Evaluation Harness in a zero-shot setting without a chat template.
We select the answer with the highest unnormalized conditional log-likelihood and report answer-choice accuracy.
\clearpage

\section{Experiments on a Larger Model}
\label{app:large-model}

\paragraph{Adapting LORE to Expert Parallelism.}
Under expert parallelism (EP), the $E_l$ routed experts in each MoE layer $l$ are distributed across $G$ devices into disjoint partitions $\{\mathcal{G}_{l,g}\}_{g=1}^{G}$, each hosting $M_l = E_l / G$ local experts.
Directly applying global cost ranking under EP introduces a tension: uniform expert-level load balancing opposes within-layer concentration, whereas ranking all $E_l$ experts globally can concentrate low-cost experts onto a subset of devices and create stragglers.
To decouple cross-device load balancing from within-device concentration, we instantiate LORE at the partition level.
Specifically, GLM-4.5-Air~\citep{glmteam2025glm45} contains $E_l = 128$ routed experts and one shared expert per MoE layer with $k_l = 8$ routed experts activated per token; we set $G = 4$ ($M_l = 32$ routed experts per partition) while leaving native full-pool routing, token dispatch, and the shared expert unchanged.
Within each partition $\mathcal{G}_{l,g}$, we rank the $M_l$ local experts in descending order of their accumulated Top-$k_l$ counts to obtain local ranks $r_{l,i} \in \{0, \dots, M_l - 1\}$ and assign cosine routing costs
\begin{equation}
c_{l,i} = \frac{1}{2}\left[1 - \cos\!\left(\frac{\pi r_{l,i}}{M_l - 1}\right)\right], \qquad i \in \mathcal{G}_{l,g},
\end{equation}
refreshing them every $R = 100$ optimizer steps as in the main experiments.
Let $p_{l,t,i}^{(g)} = \exp(z_{l,t,i}) / \sum_{j \in \mathcal{G}_{l,g}} \exp(z_{l,t,j})$ denote the within-partition router probability for token $t$.
Averaging the expected local routing cost across partitions, layers, and non-padding token positions $\mathcal{T}$ gives
\begin{equation}
\mathcal{L}_{\mathrm{route}}^{\mathrm{group}}
= \frac{1}{L}\sum_{l=1}^{L}\frac{1}{|\mathcal{T}|}\sum_{t \in \mathcal{T}}
\frac{1}{G}\sum_{g=1}^{G}\sum_{i \in \mathcal{G}_{l,g}} p_{l,t,i}^{(g)} c_{l,i}.
\end{equation}
Because the logit gradients of $\mathcal{L}_{\mathrm{route}}^{\mathrm{group}}$ sum to zero within every partition $\mathcal{G}_{l,g}$, this regularizer redistributes traffic among experts on the same device without shifting probability mass across devices.
We optimize it jointly with the task loss and the device-level load-balancing loss:
\begin{equation}
\mathcal{L}_{\mathrm{EP}}(s)
= \mathcal{L}_{\mathrm{CE}}
+ \lambda q(s)\mathcal{L}_{\mathrm{route}}^{\mathrm{group}}
+ \beta\mathcal{L}_{\mathrm{balance}}^{\mathrm{device}},
\label{eq:lore-ep-objective}
\end{equation}
where $q(s)$ and $\lambda$ follow the same warmup schedule and $\rho = 0.1$ calibration rule as in the main experiments, and $\mathcal{L}_{\mathrm{balance}}^{\mathrm{device}}$ (weighted by $\beta > 0$) penalizes imbalance in the aggregate token assignments across the $G$ EP ranks rather than across individual experts.
This formulation keeps cross-device utilization balanced while concentrating workloads onto fewer experts within each partition.
After training, the shared expert is kept intact and routed experts are pruned at target ratio $\gamma$ based on final-100-step usage statistics.

\begin{table}[!ht]
\centering
\caption{
Performance of GLM-4.5-Air across code generation and medical question answering at two compression ratios.
Baseline denotes the uncompressed Standard-SFT model.
Scores and compression ratios are reported as percentages.
Average is the unweighted mean of the three benchmark scores.
Bold marks the best result at each compression ratio.
}
\label{tab:large_model_results}
\vspace{2pt}
\small
\setlength{\tabcolsep}{5pt}
\renewcommand{\arraystretch}{0.98}
\begin{tabular}{@{}lclrrrr@{}}
\toprule
\multirow{2}{*}{Model} &
\multirow{2}{*}{Compression} &
\multirow{2}{*}{Method} &
\multicolumn{2}{c}{Code Generation} &
\multicolumn{1}{c}{Medical QA} &
\multirow{2}{*}{Average} \\
\cmidrule(lr){4-5}\cmidrule(lr){6-6}
& & & HumanEval+ & MBPP+ & MedMCQA & \\
\midrule
\multirow{13}{*}{GLM-4.5-Air}
& 0\% & Baseline & 78.66 & 73.02 & 74.11 & 75.26 \\
\cmidrule(l){2-7}
& \multirow{6}{*}{25\%}
& DiEP & 68.29 & 64.02 & 69.85 & 67.39 \\
& & REAP & 75.61 & 68.52 & 74.35 & 72.83 \\
& & MoBE & 76.22 & \textbf{70.90} & 73.03 & 73.38 \\
& & HC-SMoE & 75.61 & 70.11 & 70.17 & 71.96 \\
& & MoE-Slimming & 71.95 & 69.05 & 73.87 & 71.62 \\
& & LORE (ours) & \textbf{78.05} & 69.84 & \textbf{74.95} & \textbf{74.28} \\
\cmidrule(l){2-7}
& \multirow{6}{*}{50\%}
& DiEP & 43.90 & 46.83 & 65.05 & 51.93 \\
& & REAP & 68.90 & 66.40 & 72.39 & 69.23 \\
& & MoBE & 51.22 & 47.62 & 57.71 & 52.18 \\
& & HC-SMoE & 61.59 & 58.99 & 57.47 & 59.35 \\
& & MoE-Slimming & 70.12 & 67.20 & 72.08 & 69.80 \\
& & LORE (ours) & \textbf{75.61} & \textbf{67.99} & \textbf{73.11} & \textbf{72.24} \\
\bottomrule
\end{tabular}
\end{table}

\clearpage

\section{Experiments on Continued Training}
\label{app:continued_training}
\label{app:Experiments on Continued Training}
To examine whether LORE extends beyond domain-specific supervised fine-tuning, we evaluate it in a continued-training (CT) setting. Starting from OLMoE-7B, we continue training on its original pretraining corpus for 10,000 steps. To keep the training budget aligned without an extra post-compression fine-tuning stage, we compare LORE with the three baselines from our main experiments that require no post-compression fine-tuning, DiEP, REAP, and HC-SMoE, at compression ratios of 25\% and 50\%. Table~\ref{tab:ct_results} reports performance on ARC-Challenge (ARC-c), ARC-Easy (ARC-e), COPA, MMLU, and BoolQ, using the uncompressed Standard CT model as a reference.

LORE achieves the highest average score among the compressed methods at both compression ratios. At 25\% compression, it leads on all five benchmarks, attaining an average score of 62.42\%, which exceeds the strongest baseline, HC-SMoE, by 3.31 percentage points. At 50\% compression, LORE achieves an average score of 48.28\%, outperforming HC-SMoE (46.57\%) and REAP (45.49\%), with the highest scores on MMLU and BoolQ. Although all compressed models remain below the uncompressed reference, these results support the applicability of adaptation before pruning to continued training, with LORE retaining more of the reference model's average benchmark performance than the compared baselines.

\begin{table}[!ht]
\centering
\caption{
Performance of OLMoE-7B after continued training (CT) across five general-language benchmarks.
Standard CT denotes the uncompressed baseline.
All scores and compression ratios are reported as percentages; Average is the unweighted mean across the five benchmarks.
Bold marks the best result at each compression ratio.
}
\label{tab:ct_results}
\vspace{2pt}
\small
\setlength{\tabcolsep}{4.5pt}
\renewcommand{\arraystretch}{0.98}
\begin{tabular}{@{}lclrrrrrr@{}}
\toprule
\multirow{2}{*}{LLM} & \multirow{2}{*}{Compression} &
\multirow{2}{*}{Method} &
\multicolumn{5}{c}{General-Language Benchmarks} &
\multirow{2}{*}{Average} \\
\cmidrule(lr){4-8}
& & & ARC-c & ARC-e & COPA & MMLU & BoolQ & \\
\midrule
\multirow{9}{*}{OLMoE-7B}
& 0\%
& Standard CT & 49.23 & 76.73 & 90.00 & 50.05 & 75.38 & 68.28 \\
\cmidrule(l){2-9}
& \multirow{4}{*}{25\%}
& DiEP & 27.39 & 34.72 & 53.00 & 23.91 & 51.22 & 38.05 \\
& & REAP & 40.96 & 65.36 & 86.00 & 28.17 & 67.86 & 57.67 \\
& & HC-SMoE & 40.61 & 68.48 & 86.00 & 34.05 & 66.39 & 59.11 \\
& & LORE (ours) & \textbf{45.14} & \textbf{72.85} & \textbf{87.00} & \textbf{36.90} & \textbf{70.21} & \textbf{62.42} \\
\cmidrule(l){2-9}
& \multirow{4}{*}{50\%}
& DiEP & 24.83 & 28.87 & 61.00 & 24.90 & 44.50 & 36.82 \\
& & REAP & \textbf{30.46} & 45.29 & \textbf{76.00} & 23.71 & 51.99 & 45.49 \\
& & HC-SMoE & 28.58 & \textbf{49.20} & 69.00 & 24.10 & 61.99 & 46.57 \\
& & LORE (ours) & 29.95 & 48.57 & 74.00 & \textbf{26.48} & \textbf{62.42} & \textbf{48.28} \\
\bottomrule
\end{tabular}
\end{table}

\clearpage
\section{Ablation of Pruning Strategies}
\label{app:medmcqa-pruning}

We compare three pruning strategies on OLMoE-7B and Qwen3-30B at routed-expert pruning ratios of 25\% and 50\%, using MedMCQA accuracy for evaluation.

\paragraph{Pruning Strategies.}
\emph{Cross-layer frequency}, used by LORE, serves as the pruning baseline: it ranks experts across all layers by their layer-normalized routing frequencies and removes the lowest-ranked experts, allowing pruning ratios to vary across layers.
\emph{Cross-layer softmax mean} retains global ranking but scores each expert by its mean pre-selection softmax probability over all valid calibration tokens.
Probabilities are included even when the expert is not selected by Top-$k$ routing, and all experts are eligible for pruning.
\emph{Uniform layer-wise pruning} ranks experts by frequency within each layer and removes the same fraction from every layer.

\paragraph{Expert-Importance Scoring.}
Table~\ref{tab:pruning_ablation} shows that cross-layer softmax-mean scoring closely matches the cross-layer frequency baseline on both models.
This similarity is consistent with an alignment between probability-based expert importance and actual token usage after adaptation, supporting routing frequency as a practical signal for identifying experts to retain.

\paragraph{Layer-Adaptive Budget Allocation.}
Uniform layer-wise pruning yields lower accuracy than the cross-layer frequency baseline, with the largest gap of 8.27 percentage points on OLMoE-7B at 50\% pruning.
This pattern suggests that layers differ in their tolerance to expert removal, highlighting the importance of layer-adaptive pruning budgets.
Cross-layer allocation accommodates these differences by allowing each layer to retain a different number of experts.

\begin{table}[!ht]
\centering
\caption{
MedMCQA accuracy (\%) across pruning strategies.
LORE uses cross-layer frequency ranking; bold marks the best result at each pruning ratio.
}
\label{tab:pruning_ablation}
\vspace{2pt}
\small
\setlength{\tabcolsep}{6pt}
\renewcommand{\arraystretch}{0.98}
\begin{tabular}{@{}lcrrr@{}}
\toprule
\multirow{2}{*}{LLM} &
Pruned &
Cross-layer &
Uniform &
\multirow{2}{*}{LORE (ours)} \\
& experts (\%) & softmax mean & layer-wise & \\
\midrule
\multirow{2}{*}{OLMoE-7B}
& 25\% & 52.59 & 51.47 & \textbf{52.95} \\
& 50\% & 51.35 & 43.39 & \textbf{51.66} \\
\midrule
\multirow{2}{*}{Qwen3-30B}
& 25\% & 74.30 & 73.61 & \textbf{74.49} \\
& 50\% & 73.44 & 72.68 & \textbf{73.99} \\
\bottomrule
\end{tabular}
\end{table}

\clearpage
\section{Expert Routing Dynamics}
\label{app:expert_routing}

We analyze expert usage during medical-domain fine-tuning with LORE ($\rho=0.1$), before pruning. Both OLMoE-7B and Qwen3-30B are trained for 1,429 steps. Following Eq.~(8), for a step window $\mathcal{W}$, the routing share of expert $i$ in layer $l$ is
\begin{equation}
    f_{l,i}(\mathcal{W})
    =
    \frac{H_{l,i}(\mathcal{W})}
         {\sum_{j=1}^{E_l} H_{l,j}(\mathcal{W})},
    \label{eq:appendix_routing_share}
\end{equation}
where $H_{l,i}(\mathcal{W})$ counts Top-$k_l$ assignments over non-padding tokens within $\mathcal{W}$. We report this layer-normalized share as a percentage, matching the usage measure used for pruning.

\begin{figure}[!htbp]
    \centering
    \includegraphics[width=0.72\linewidth]{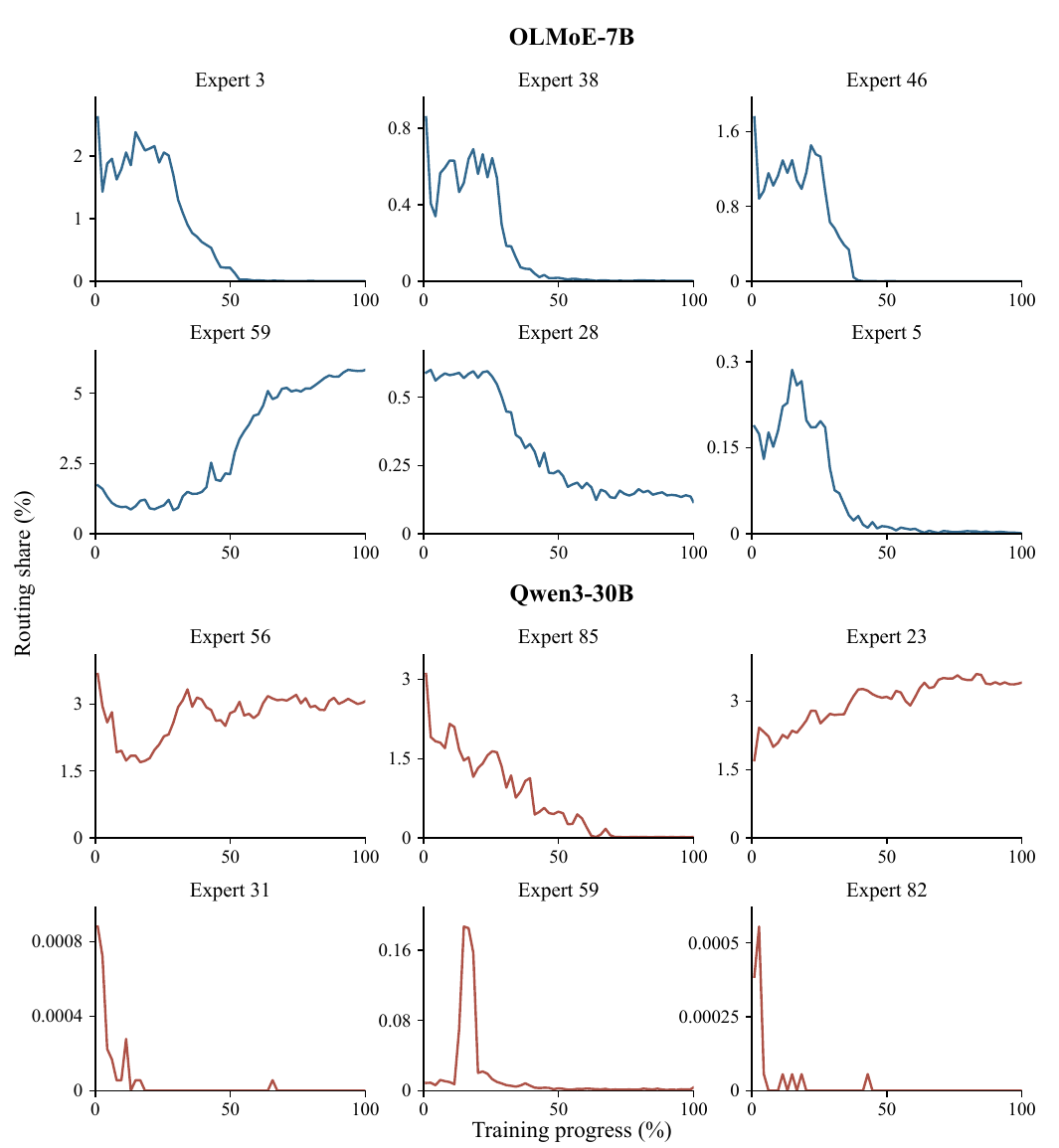}
    \caption{
        Expert routing trajectories during LORE fine-tuning.
        OLMoE-7B examples are from layer 8; Qwen3-30B examples are from layer 24.
        Each curve tracks a fixed expert using 25-step aggregation windows.
        Vertical scales vary across panels.
    }
    \label{fig:expert_trajectories}
\end{figure}

\paragraph{Divergent trajectories from similar initial usage.}
Figure~\ref{fig:expert_trajectories} shows that experts with comparable initial routing shares can evolve differently during adaptation. For example, Qwen3-30B Experts 85 and 23 start at similar usage levels, but the former gradually loses traffic while the latter becomes more active. Other experts become inactive over extended intervals, whereas some, such as OLMoE-7B Expert 28, continue to receive a small but nonzero share of assignments. Initial popularity therefore does not uniquely determine an expert's subsequent usage: adaptation can amplify, suppress, or preserve its participation.

\begin{figure}[!htbp]
    \centering
    \includegraphics[width=0.75\linewidth]{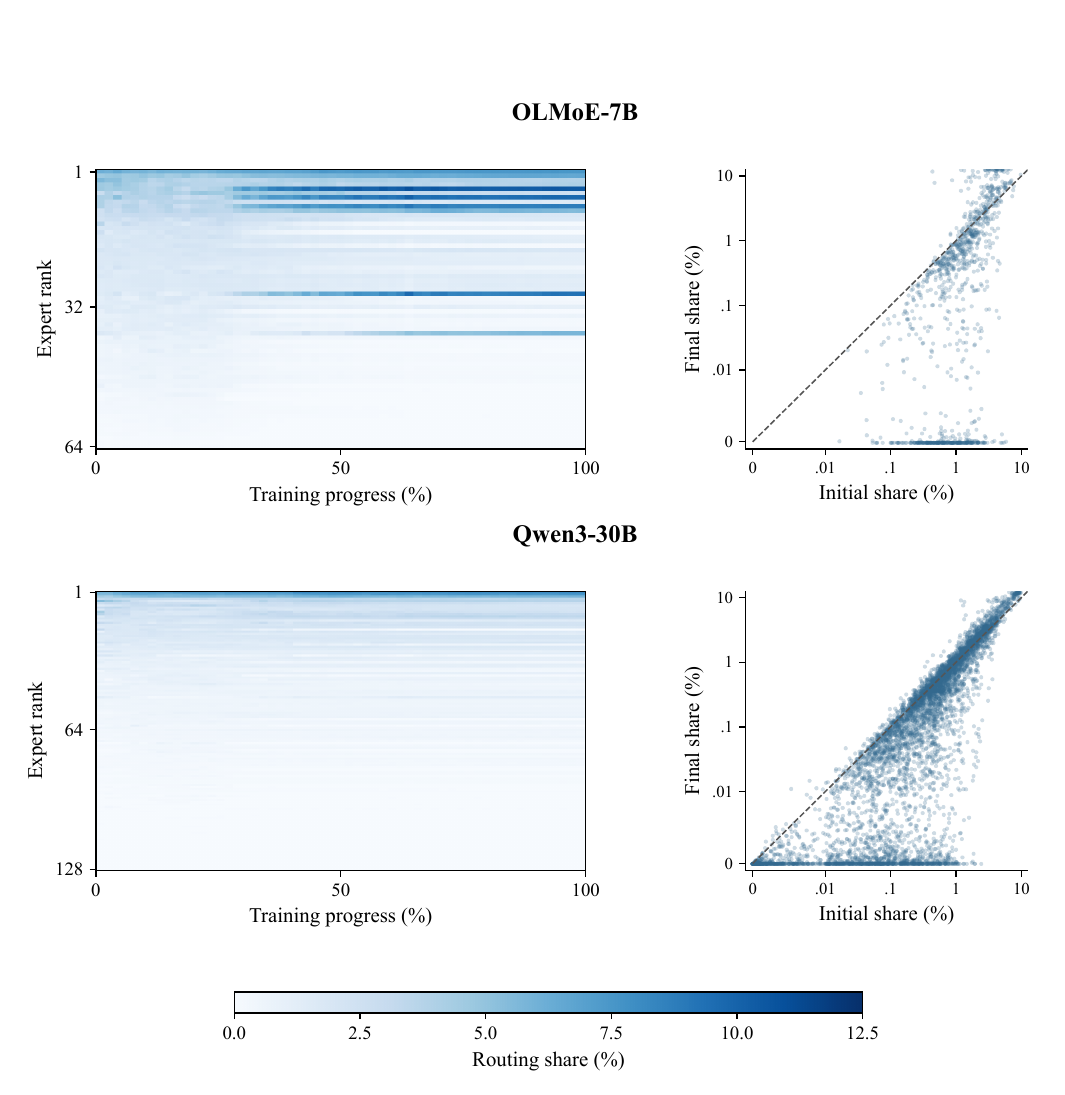}
    \caption{
        Routing evolution within and across layers.
        Left: all experts in OLMoE-7B layer 8 and Qwen3-30B layer 24, ordered once by initial usage with a shared color scale.
        Right: initial versus final shares for all 1,024 OLMoE-7B and 6,144 Qwen3-30B layer--expert pairs, measured over steps 1--286 and 1330--1429.
        The dashed line denotes equal shares.
        Symmetric-log axes retain zeros and are linear below $0.01\%$.
    }
    \label{fig:expert_routing_distributions}
\end{figure}

\paragraph{Consolidation and preservation of specialized experts.}
The heatmaps and all-expert scatter plots in Figure~\ref{fig:expert_routing_distributions} place these trajectories in a broader context. The simultaneous growth of some experts and decline of others reflects LORE consolidating transferable workloads onto a smaller active pool through joint adaptation. Meanwhile, the persistence or rise of initially low-frequency experts aligns with Section~3.2: when an expert provides capabilities that are difficult for peers to substitute without increasing $\mathcal{L}_{\mathrm{CE}}$, task gradients counteract its routing cost and preserve its traffic. Together, these dynamics illustrate how adaptation before pruning brings post-training expert usage into closer alignment with task necessity than static initial activation counts.

\clearpage

\section{Layer-wise Expert Pruning Across Tasks}
\label{app:layerwise_pruning}

\begin{figure}[!htbp]
    \centering
    \includegraphics[width=0.76\linewidth]{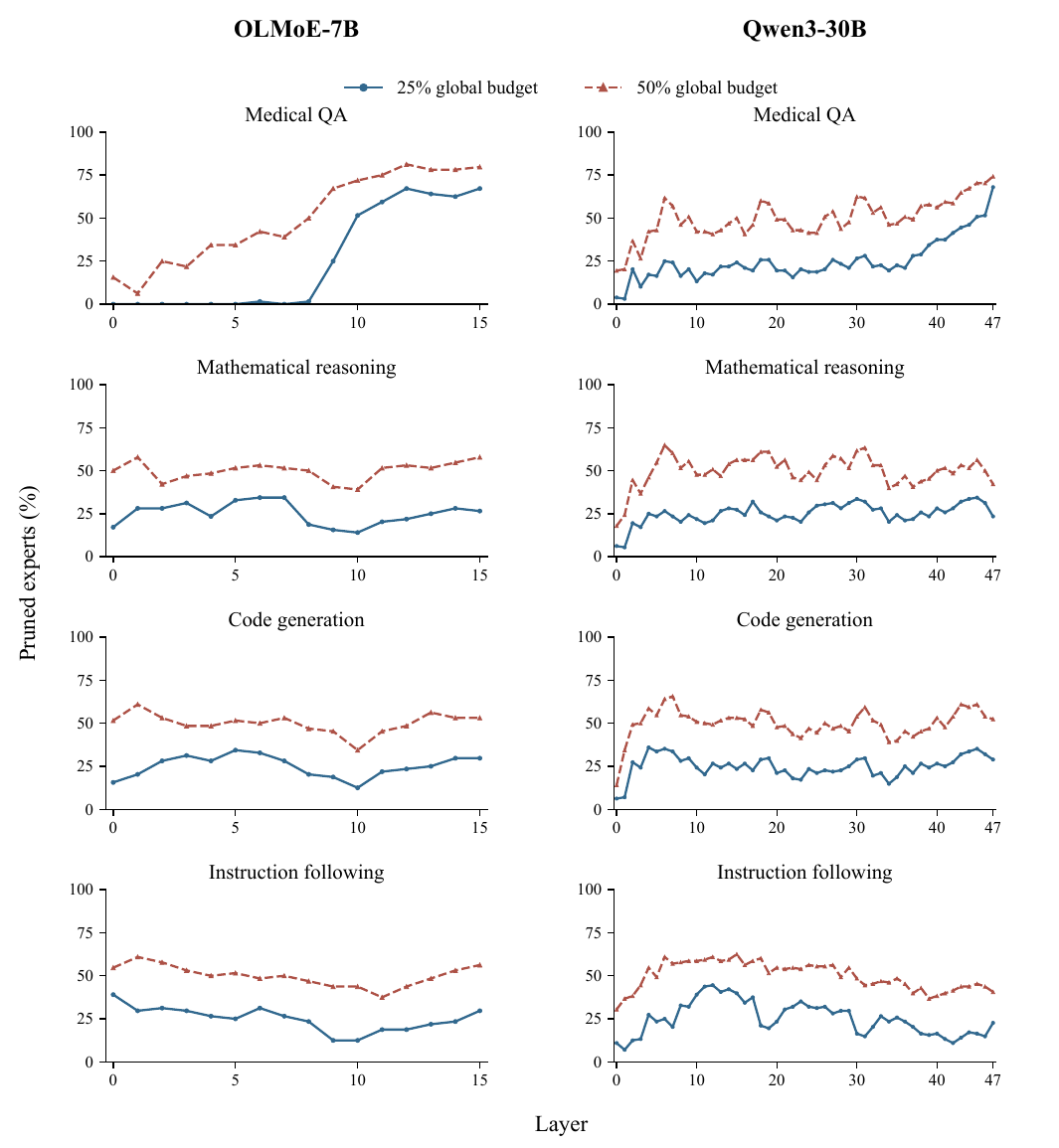}
    \caption{
        Layer-wise expert pruning across four tasks.
        Columns correspond to OLMoE-7B and Qwen3-30B.
        Each panel compares 25\% and 50\% global expert-count budgets from one task-specific checkpoint trained with $\rho=0.1$.
        The vertical axis gives the percentage of experts selected for pruning in each layer; layer indices are zero-based.
    }
    \label{fig:layerwise_pruning_tasks}
\end{figure}

Figure~\ref{fig:layerwise_pruning_tasks} shows how the resulting pruning budget is distributed across layers. Each panel compares 25\% and 50\% global budgets using the same task-specific checkpoint and final-100-step routing statistics.

The allocation varies across both depth and task. Medical fine-tuning concentrates pruning in later layers, whereas OLMoE-7B's math and code runs show more even allocations. Qwen3-30B consistently retains more experts in its first two layers, but heavier pruning shifts from later layers in medical QA to intermediate layers in instruction following. These patterns illustrate LORE's adaptation-before-pruning principle: expert selection follows the learned usage distribution rather than a uniform layer-wise quota.

\end{document}